\pdfoutput=1
\documentclass[conference]{IEEEtran}
\usepackage{times}
\usepackage[numbers]{natbib}
\usepackage[bookmarks=true]{hyperref}
\usepackage{graphicx}
\usepackage{amsmath,amssymb}
\usepackage{booktabs}
\usepackage{tabularx}
\usepackage{capt-of}
\newcommand{\figref}[1]{Fig.~\ref{#1}}
\begin{document}
\title{AGCCD: Agentic Gripper and Controller Co-Design with Causal Failure Tracing}
\author{\IEEEauthorblockN{Uksang Yoo, Anton Kourakin, Alvin Zhu, Kaiyuan Chen, Shuangyu Xie, Cael Magner, and Ken Goldberg}
\IEEEauthorblockA{University of California, Berkeley}}
\twocolumn[{%
\renewcommand\twocolumn[1][]{#1}%
\maketitle
\begin{center}
\vspace{-1.4em}
\includegraphics[width=0.93\textwidth]{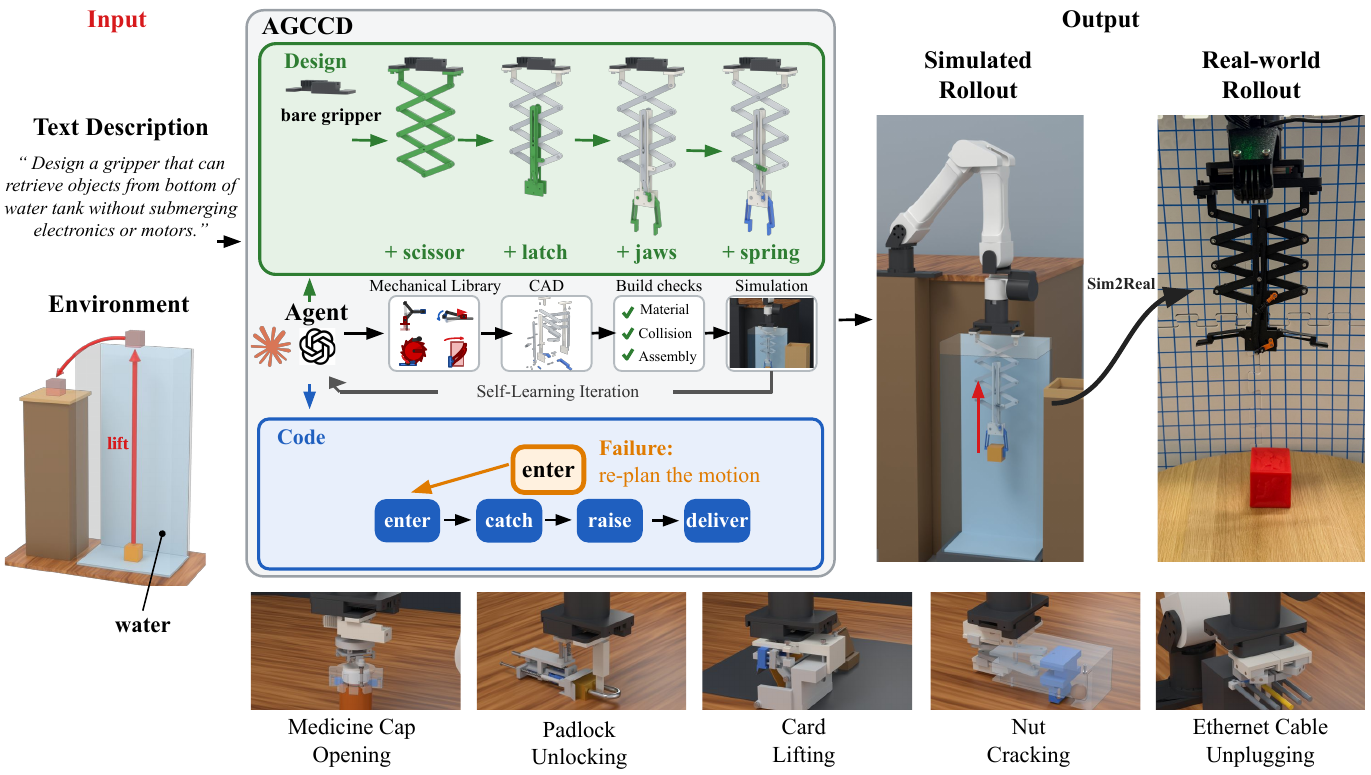}
\vspace{-0.5em}
\captionof{figure}{\textbf{AGCCD: agentic gripper and controller co-design.} Given a task description and an environment model, agents use a parametric mechanism library, reusable CAD components, mechanical verification tools, and physics simulation to jointly synthesize underactuated gripper mechanisms (green) and closed-loop controllers (blue). In the retrieval-from-water example, the agent progressively adds a scissor linkage, latch, jaws, and spring to the gripper while revising the control code in response to execution failures. The rightmost image is a real photo of the fabricated gripper on the physical robot. The bottom row shows the other five evaluation tasks in simulation.}
\label{fig:teaser}
\end{center}
}]

\begin{abstract}
The manipulation capabilities of a robot depend jointly on its gripper design and controller. Task-level performance provides limited information about how to revise either. We propose AGCCD, an agentic AI framework that designs both a gripper and its controller, synthesizing a multi-part underactuated mechanism for a single-actuator parallel-jaw gripper together with the closed-loop control code that operates it. Given a natural language task description, models of the objects and environment, and success criteria, AGCCD uses a design harness comprising a library of 28 parametric mechanisms, reusable CAD components, physics simulation, and mechanical verification tools. Agents specify the desired mechanism motions, forces, and contact events with respect to gripper actuation as a motion program, synthesize mechanisms and executable control code, trace failures in simulated execution to their causes, and iteratively revise the mechanical design and controller. We evaluate AGCCD on six manipulation tasks that require mechanical sequencing, alignment, force amplification, and reach extension. In preliminary simulation experiments, AGCCD completes all six tasks, whereas stock gripper fingers succeed only on Ethernet cable unplugging, for which AGCCD improves throughput by 446\%. Revisions guided by finite-element feedback reduce peak stress by a median of 91\%. We also demonstrate a synthesized mechanism on a physical robot. Project website: \url{http://agentic-design.github.io/}
\end{abstract}

\IEEEpeerreviewmaketitle

\section{Introduction}
\label{sec:intro}

The manipulation capabilities of a robot are determined by both its gripper design and its controller. Single-actuator parallel-jaw grippers are widely used because they are low-cost, lightweight, and reliable~\cite{mason2012simplehand}, but they have limited ability to coordinate multiple contacts, generate large forces, or operate in confined spaces. Underactuated mechanisms can extend these capabilities without additional actuators by transforming gripper actuation into task-specific sequences of motions and forces, as in classical devices such as nutcrackers, ratchets, and cap wrenches~\cite{brown1868movements,birglen2008underactuated}. Developing such mechanisms for new tasks, however, typically requires substantial task-specific engineering and iterative refinement of both the gripper and controller.

The mechanical requirements of a design are under-specified without the controller that operates it. A key insertion mechanism operated by an open-loop controller may require a large capture zone to accommodate uncertainty in the lock pose, whereas a closed-loop controller that detects misalignment and adjusts the arm pose may succeed with a smaller one. Conversely, mechanical self-alignment and contact with the environment can reduce the need for sensing and corrective motion~\cite{dafle2014extrinsic}. Co-designing the gripper and controller may improve task throughput by increasing task success or reducing execution time.

Both articulated mechanisms and closed-loop controllers have discrete structures and continuous parameters, and task-level performance alone may not indicate whether a failure calls for a change to the mechanism topology or geometry, the robot motion, or the feedback and recovery behaviors of the controller. Agentic AI can make structural changes to both through iterative reasoning, code generation, and interaction with design tools~\cite{yao2023react,shinn2023reflexion,makatura2023llm}. However, a mechanism that works in simulation may contain joints that cannot be physically realized, parts that interfere during actuation, or components that fail under load. Agents therefore need design resources that encode mechanical knowledge and tools that verify physical validity.

We propose AGCCD (\figref{fig:teaser}), an agentic AI framework that designs both the gripper, as a multi-part underactuated mechanism, and the closed-loop controller that operates it. The AGCCD harness provides a library of 28 parametric mechanisms, reusable CAD components for 3D-printed parts and standard hardware, and mechanical verification tools for kinematic validity, joint realization, geometric interference, assembly feasibility, and structural strength. Agents express a manipulation strategy as a motion program relating the desired mechanical interactions to arm motion and gripper actuation, synthesize mechanisms and graph-based control code~\cite{chen2026gap}, and evaluate both together in simulation. They trace each failure to a mechanical, controller, strategy, or observability limitation and revise the corresponding part of the design, controller, or strategy. This lets agents decide which aspects of a task to realize mechanically and which through robot motion and feedback control.

Our contributions are as follows:
\begin{itemize}
    \item AGCCD, an agentic AI framework that integrates a mechanical design harness, physics simulation, and control code synthesis for co-design of multi-part underactuated gripper mechanisms and controllers. We hypothesize that co-design yields higher throughput than optimizing the gripper or controller alone (H1).
    \item An iterative co-design approach in which agents trace simulated execution failures to their causes and jointly revise mechanical designs, closed-loop controllers, and manipulation strategies. We hypothesize that this resolves failures in fewer iterations than task-level feedback alone (H2).
    \item A benchmark of six manipulation tasks and a systematic evaluation of gripper and controller co-design in terms of throughput, including ablations of individual design resources and verification tools in simulation and the real world. We hypothesize that the design resources and verification tools increase the fraction of physically realizable designs (H3).
\end{itemize}

\section{Related Work}
\label{sec:related}

\textbf{Computational robot design and hardware--control co-design.}
Underactuated robot grippers exploit mechanical coupling and passive adaptation to achieve robust manipulation with limited actuation~\cite{birglen2008underactuated,dollar2010sdm,odhner2014compliant,ma2017yale,catalano2014adaptive}. Soft and granular grippers achieve similar adaptation through material compliance~\cite{rus2015design,deimel2016novel,brown2010jamming}, and analytical models can prescribe the stiffness of soft pneumatic robots at design time~\cite{yoo2021pneumatic}. Computational design methods synthesize mechanisms from desired motion trajectories~\cite{ha2018motiondesign,coros2013characters,thomaszewski2014computational} and generate task-specific end-effector geometries~\cite{ha2020fit2form,kodnongbua2022passive,liu2023tools,xu2024dgdm,yi2026hands}. To account for the interdependence of hardware and control, Ha et al.~\cite{ha2018codesign} jointly optimize design parameters and motion trajectories through sensitivity analysis, and Chen et al.~\cite{chen2020hardware} optimize hardware and control within a unified reinforcement learning framework. Related methods evolve or learn morphology and control together for simulated agents~\cite{sims1994evolving,lipson2000automatic,schaff2019jointly,wang2019neural,luck2020data,pathak2019learning,gupta2021embodied} and soft robots~\cite{spielberg2019learning,wang2023softzoo,bai2025softhands}, often over graph-grammar design spaces~\cite{zhao2020robogrammar}. These approaches require a predefined parameterization of the hardware, the controller, or both. AGCCD instead lets agents explore mechanism topologies, component geometries, and manipulation strategies without a fixed parameterization, so that the mechanical requirements can evolve with the control strategy.

\textbf{Agentic mechanical design.}
Large language models (LLMs) have been studied as tools for robot design and fabrication~\cite{stella2023llmdesign,makatura2023llm}. Finite-element feedback~\cite{jadhav2024llmdesigner} and physical verification~\cite{berger2026physics} have been integrated into LLM-based structural optimization and CAD generation, and recent benchmarks evaluate whether generated designs satisfy engineering constraints~\cite{singh2026cadengbench}. In robotics, Text2Robot~\cite{ringel2024text2robot} couples generative morphology design with body--controller optimization, and Debate2Create~\cite{qiu2025debate2create} uses design and control agents to optimize robot morphology and reward functions. RoboMoRe~\cite{fang2025robomore} jointly optimizes morphology and reward with LLMs, and PneuGen~\cite{zhong2026pneugen} applies agentic co-design to soft pneumatic robots. Most closely related, RobotSmith~\cite{lin2025robotsmith} and VLMgineer~\cite{gao2026vlmgineer} use foundation models and physics simulation to co-design task-specific tools and the robot motions that operate them. AGCCD extends agentic co-design to multi-part underactuated mechanisms that transform the single-degree-of-freedom actuation of a parallel-jaw gripper into coordinated motion sequences through mechanical coupling and force transmission.

\textbf{Agentic robotics.}
Code as Policies~\cite{liang2023cap} generates executable robot policies by composing perception, planning, and control primitives, and language agents refine their plans from environment feedback~\cite{huang2022inner,yao2023react,shinn2023reflexion}. REFLECT~\cite{liu2023reflect} summarizes robot experiences to explain and correct execution failures. RoboSimStudio~\cite{chen2026robosimstudio} enables humans and coding agents to construct and modify robot environments, physical models, and simulation parameters, and Graph-as-Policy (GaP)~\cite{chen2026gap} represents policies as directed graphs of modular robot skills that agents refine through simulated execution. \citet{chen2026controlled} study how foundation models, skill libraries, feedback representations, and curricula affect agent-generated manipulation policies. AGCCD builds on RoboSimStudio for simulation and GaP for control code synthesis and execution. Unlike these frameworks, which optimize policies for a given embodiment, AGCCD co-designs the gripper and controller.

\section{Problem Formulation}
\label{sec:problem}

\textbf{Assumptions.} We consider a robot arm with a single-actuator parallel-jaw gripper whose two carriages move symmetrically. The arm, gripper base, workspace, and sensor configuration are known and fixed. A task is specified by (a) a natural language instruction, (b) geometric models of the objects and environment, (c) a distribution of initial object configurations $p(x)$, and (d) task success criteria. The generated mechanism mounts on the existing gripper carriages without additional actuators.

\textbf{Gripper and controller co-design.} Let $d\in\mathcal{D}$ denote the mechanical design, including its topology (the arrangement and connectivity of components), geometry, and mechanical properties, and let $c\in\mathcal{C}$ denote executable closed-loop control code represented as a directed graph of robot skills~\cite{chen2026gap}. We jointly optimize the mechanical design and control code to maximize throughput, the expected number of successful task executions per unit time,
\begin{equation}
    \max_{d\in\mathcal{D},\,c\in\mathcal{C}}\ \Phi(d,c)
    =\frac{\mathbb{E}_{x\sim p(x)}[R(d,c,x)]}{\mathbb{E}_{x\sim p(x)}[T(d,c,x)]}
    \quad\text{s.t.}\quad B(d,c)=1,
    \label{eq:codesign}
\end{equation}
where $R(d,c,x)\in\{0,1\}$ indicates task success and $T(d,c,x)$ is the execution time, including repeated actuation and recovery behaviors, so time spent on failed executions also reduces throughput. $B(d,c)$ indicates whether the design satisfies kinematic, geometric, assembly, and structural constraints under controller execution (Sec.~\ref{sec:buildability}). Since $\mathcal{D}$ and $\mathcal{C}$ both contain discrete structures and continuous parameters, AGCCD searches them with agents rather than through a fixed parameterization.

\section{Method}
\label{sec:method}

\subsection{Manipulation Strategy and Motion Program}

\begin{figure}[t]
\centering
\includegraphics[width=0.95\columnwidth]{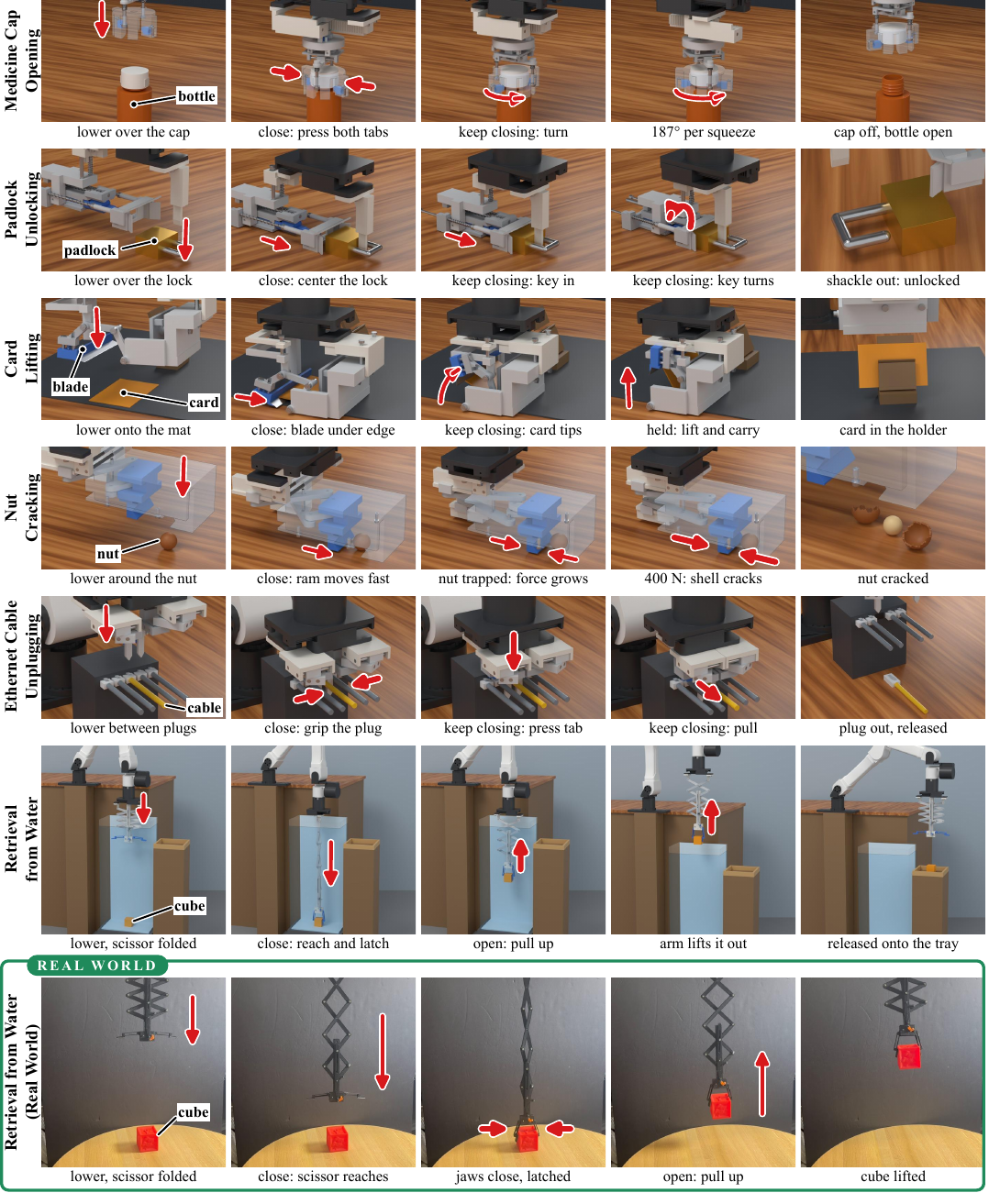}
\caption{\textbf{Simulated and real-world execution.} The synthesized mechanisms and controllers realize task-specific sequences of motions and contacts through arm motion and gripper actuation. Arrows indicate the directions of motion and force transmission. The bottom row shows frames from the physical robot.}
\label{fig:rollouts}
\end{figure}

The arm provides approach, transport, and withdrawal motions, while the mechanism converts gripper actuation into task-specific motions and forces. Opening a padlock requires aligning a key with the keyway, inserting it, and rotating it. Rather than assigning a separate robot action to each operation, a mechanism can sequence them within a single gripper stroke (\figref{fig:rollouts}). We represent the intended sequence as a motion program $\mathcal{M}=(m_1,\ldots,m_K)$, where each phase $m_k$ specifies the arm motion or pose, gripper actuation, desired mechanism output motions and forces, and contact events. Expressing these requirements with respect to gripper actuation lets agents allocate the gripper stroke across mechanical operations, including those spanning repeated actuation cycles. Per-phase completion criteria, such as key insertion depth, provide intermediate feedback beyond terminal task success. During execution, gripper displacement and motor effort indicate whether the intended interactions have occurred.

\subsection{AGCCD Harness}
\label{sec:buildability}

\textbf{Mechanism library.} The library contains 28 parametric mechanisms spanning linkages, cams, ratchets, toggles, mechanical sequencers, and compliant mechanisms. The selection covers the basic motion and force transformations in a standard mechanism reference~\cite{sclater2011mechanisms}, including linear-to-rotary conversion, force amplification, motion accumulation, sequencing, and latching. Each is a parameterized simulation model with defined input and output interfaces. We verify simulated input--output relationships against analytical kinematics where available. Agents select mechanisms by their motion and force transmission characteristics, adjust their parameters, and compose them to realize the motion program.

\textbf{CAD library.} Reusable CAD components cover mounting interfaces, joints, mechanical connections, and standard hardware such as pins, bearings, fasteners, and springs. Agents build CAD assemblies that map each simulated body to a physical component, so the verification tools can check whether simulated joints and motion ranges are physically realizable.

\textbf{Mechanical analysis.} Let $q_g$ denote the relative gripper displacement and $f_g$ the corresponding actuation force. For an ideal quasi-static transmission with a stationary arm, a single output coordinate $q$, and negligible energy dissipation or change in stored energy, the principle of virtual work gives
\begin{equation}
    f_g\,\delta q_g = Q\,\delta q,
    \label{eq:virtual-work}
\end{equation}
where $Q$ is the generalized output force corresponding to $q$. A toggle amplifies force at the expense of displacement, while a ratchet accumulates output motion over repeated strokes. Agents use these relationships to select and size components.

\textbf{Kinematic and geometric verification.} AGCCD checks solid geometry, mechanical connectivity, joint realization, joint limits, geometric interference, and consistency between the simulation model and CAD assembly. Joint verification perturbs CAD components along the degrees of freedom that the simulated joints should constrain, identifying missing constraints, excessive clearance, and insufficient guide engagement.

\textbf{Assembly verification.} AGCCD checks collision-free insertion paths within a prescribed set of candidate motions, fastener accessibility, and support of partially assembled components, with at most two component groups requiring manual support. Failed checks identify the components and assembly steps to revise.

\textbf{Structural verification.} Contact forces, joint reaction forces, and actuator loads from simulated execution are mapped to the corresponding CAD surfaces. Small-strain finite-element analysis estimates component stresses and deflections under task and jam loads, accounting for the orientation-dependent strength of 3D-printed parts. AGCCD requires a safety factor of 1 under task and jam loads and reports violations with the affected geometry and stresses.

Together, these checks determine $B(d,c)$ in Eq.~\eqref{eq:codesign}. Because they return component-level feedback rather than a binary signal, agents can revise specific deficiencies without regenerating the entire design.

\subsection{Closed-Loop Control Code Synthesis}

\begin{figure}[t]
\centering
\includegraphics[width=\columnwidth]{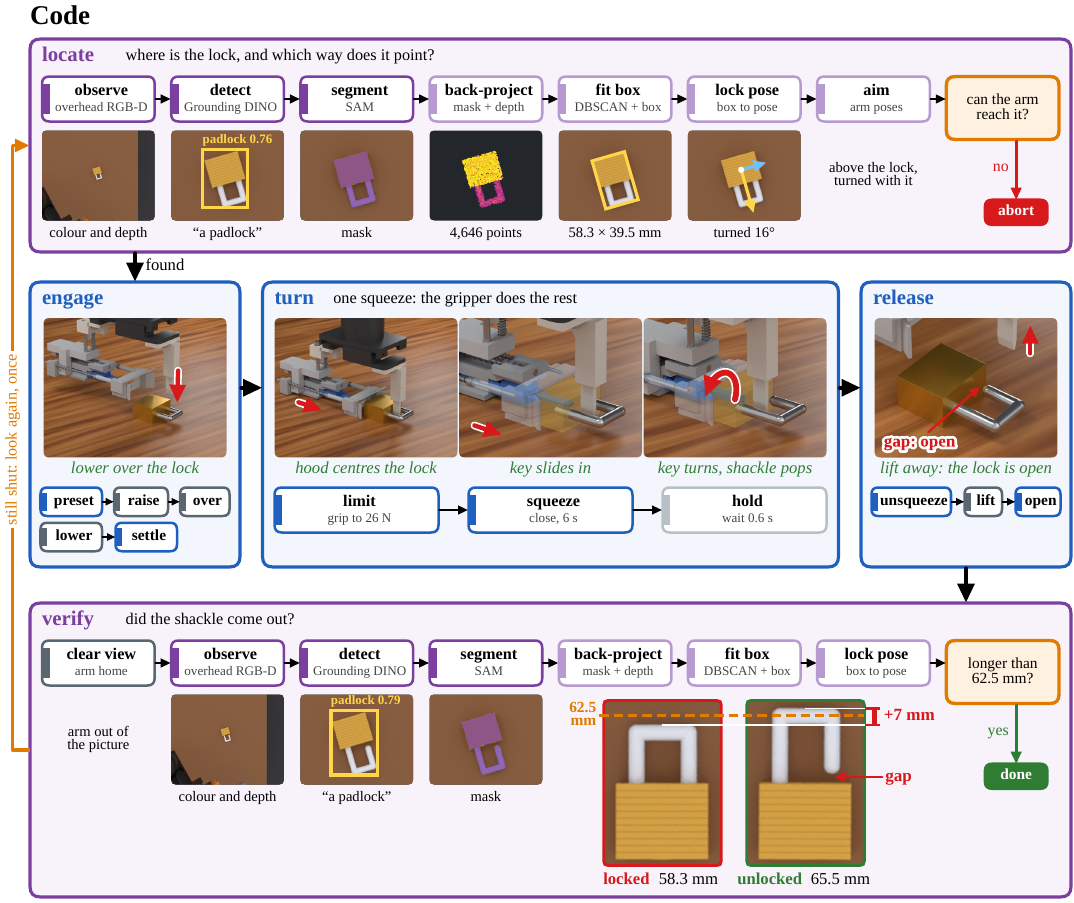}
\caption{\textbf{Control code graph for padlock unlocking.} Nodes execute robot skills and acquire observations, while conditional edges select subsequent actions, including repeated actuation and recovery from execution failures.}
\label{fig:graphs}
\end{figure}

Following GaP~\cite{chen2026gap}, we represent the control code $c$ as a directed graph $\mathcal{G}=(V,E)$, where the nodes $V$ execute arm motions, gripper actuation, and observations, and the edges $E$ encode data and control dependencies (\figref{fig:graphs}). Agents construct the graph from the motion program and the mechanism, with conditional transitions based on execution outcomes. Controller parameters follow from the mechanical design, including gripper displacement and force setpoints, the number of actuation cycles, and observation thresholds for detecting mechanical events. During contact, controllers rely primarily on proprioception (arm joint positions, gripper displacement, and motor effort) to track progress through the mechanism's motion sequence. Controllers run without an LLM in the control loop, and the modular graph lets agents revise individual nodes after a failure.

\subsection{Iterative Gripper and Controller Co-Design}
\label{sec:tracing}

AGCCD simulates each mechanism and controller in RoboSimStudio~\cite{chen2026robosimstudio}, recording robot and object states, contacts, mechanism configurations, and the observations of each graph node.

\textbf{Failure diagnosis.} When a task fails, AGCCD compares the execution trace with the motion program to find the earliest mechanical interaction or robot operation that did not complete as intended. It then tests candidate causes through targeted modifications and repeated simulation. We distinguish four types of limitations.
\textit{Mechanical limitations} occur when the mechanism cannot produce the required motions, forces, or contacts, for example due to insufficient output displacement, force amplification, or capture zone. Agents modify the mechanism and repeat the relevant verification.
\textit{Controller limitations} occur when the mechanism can produce the intended interactions but the robot does not operate it correctly. Agents adjust control parameters, modify skill nodes, or add observation-conditioned recovery, such as reseating after a failed insertion.
\textit{Strategy limitations} occur when the motion program itself is unsuitable for the task. Agents revise the motion program, which may require changes to both the mechanism and the controller.
\textit{Observability limitations} occur when the available observations cannot distinguish mechanical states that require different actions. Agents can modify the design to constrain uncertain states or to produce mechanical events detectable through gripper displacement and motor effort. Ambiguities that the available sensing cannot resolve are reported rather than resolved with privileged information.

\textbf{Design and controller revision.} Mechanism changes may require new controller parameters or execution logic, and controller changes may alter the mechanical requirements, so each revised pair is re-verified and re-simulated to confirm the improvement and detect regressions. Because a failure can often be resolved through either the gripper or the controller, the allocation of functionality between them emerges from co-design rather than being fixed in advance.

\section{Tasks in Simulation}
\label{sec:usecases}

We introduce six tasks that require mechanical functions including contact sequencing, alignment under pose uncertainty, force amplification, motion transmission, and state retention (\figref{fig:teaser}, \figref{fig:rollouts}). All tasks are simulated in MuJoCo~\cite{todorov2012mujoco} with corresponding CAD assemblies and executable control code. Each gripper carriage has 47.5\,mm of travel and a nominal force limit of 50\,N (95\,mm total jaw displacement).

\textbf{Medicine cap opening.} The robot depresses two opposing tabs of a child-resistant cap and rotates it by $340^\circ$ in a confined workspace that prevents wrist rotation. The mechanism uses spring-loaded tab pressers, a rack-and-pinion transmission, and a ratchet that accumulates rotation over repeated gripper strokes.

\textbf{Padlock unlocking.} The robot aligns a key with the keyway, inserts it, and rotates it under variations in lock pose. The mechanism uses a compliant centering hood for alignment, a spring-loaded carriage for insertion, and a helical transmission for rotation.

\textbf{Card lifting.} The robot lifts a 0.76\,mm-thick card lying flat on a surface and inserts it into a narrow slot. A linkage guides a thin wedge beneath the card and rotates it for insertion.

\textbf{Nut cracking.} The robot cracks a hazelnut that requires a modeled force of approximately 400\,N, which exceeds the nominal gripper force. A toggle linkage amplifies the gripper force, and cracking in simulation is evaluated with a prescribed shell-failure criterion.

\textbf{Ethernet cable unplugging.} The robot depresses the latch of a network cable connector and extracts it from a crowded port array without disturbing neighboring connectors. Mechanically sequenced sliding components coordinate latch depression and extraction.

\textbf{Retrieval from water.} The robot retrieves an object from the bottom of a water tank while keeping the original gripper above the water surface. A scissor linkage extends reach, and a latch retains the object during retraction.

\section{Evaluation in Simulation}
\label{sec:plan}

We measure throughput (Sec.~\ref{sec:problem}) on held-out initial object configurations, along with co-design cost and the mechanical validity of the generated designs. All comparisons share task specifications, agent models, budgets, and simulator access, and we report variability across synthesis runs.

\begin{figure}[t]
\centering
\includegraphics[width=0.82\columnwidth]{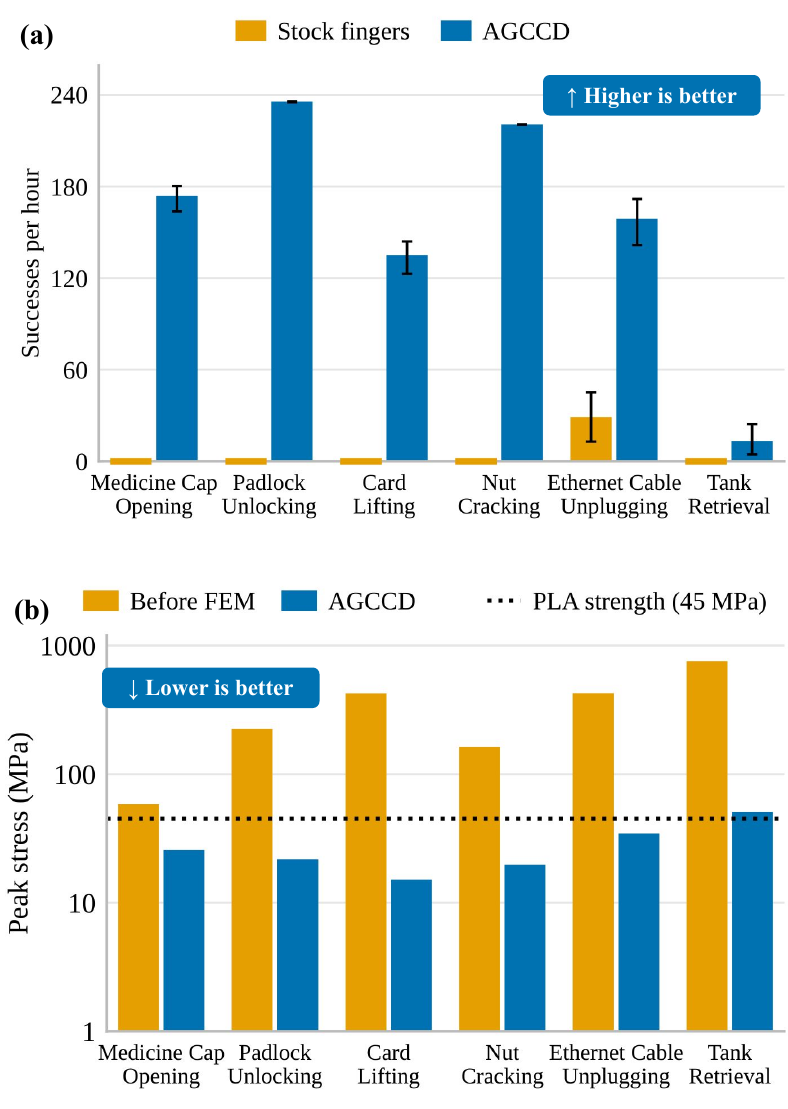}
\caption{\textbf{Preliminary results.} (a)~Successful executions per hour in simulation over 40 held-out placements per task, with 95\% confidence intervals. (b)~Peak stress in the designed robot gripper before and after finite-element feedback. The dotted line marks the strength of PLA.}
\label{fig:results}
\end{figure}

\textbf{Gripper and controller co-design (H1).} We compare AGCCD with design optimization under a fixed controller, controller optimization with a fixed mechanism, and alternating gripper and controller optimization driven by task-level performance, as well as with stock gripper fingers, simpler task-specific tools, and controllers with fixed motion sequences (\figref{fig:results}a). To examine the interdependence between gripper and controller, we evaluate selected mechanisms under different control strategies. We report throughput across iterations and computation cost.

\textbf{Failure diagnosis (H2).} We compare the full framework with variants that receive only task-level performance or no intermediate execution feedback. We also introduce controlled perturbations to mechanism geometry, robot motion, controller parameters, and observation availability, and measure whether the revisions resolve the failures without introducing new ones.

\textbf{Design harness ablations (H3).} We compare AGCCD with direct agentic design generation and with variants that remove the mechanism library, the CAD library, or the mechanical verification tools. We measure the fraction of runs that produce executable simulation models, the throughput of the resulting designs, and the computation required. After synthesis, the full verification tools separate designs that fail the task from those that succeed in simulation but cannot be fabricated or fail under load.

\textbf{Preliminary results.} Stock gripper fingers succeed only on Ethernet cable unplugging, where AGCCD increases throughput by 446\% (\figref{fig:results}a). AGCCD completes all six tasks with an average success rate of 83\%. Retrieval from water is the most challenging task. Revisions guided by finite-element feedback reduce peak stress by 56\% to 96\% (median 91\%) and bring every design below the strength of PLA except retrieval from water, which exceeds it by 13\% under jam loads (\figref{fig:results}b).

\section{Real-World Evaluation}

We fabricate the retrieval-from-water mechanism and deploy it with its controller on the physical robot (\figref{fig:rollouts}) to examine whether the assembly can be built as specified and whether its motion, force transmission, and throughput match simulation.

\section{Limitations and Future Work}

We will test H1--H3 in simulation and on physical robots across the six tasks and quantify fabrication and assembly effort. AGCCD assumes a known arm, gripper base, workspace, and sensor configuration, and considers only mechanisms driven by a single parallel-jaw actuator. We will also characterize how sim-to-real discrepancies affect co-design performance.

\renewcommand{\bibfont}{\footnotesize}
\bibliographystyle{plainnat}
\bibliography{refs}
\end{document}